\documentclass[11pt,letterpaper]{article}
\usepackage[margin=1in]{geometry}
\usepackage[T1]{fontenc}
\usepackage[utf8]{inputenc}
\usepackage{lmodern}
\usepackage{amsmath,amssymb}
\usepackage{booktabs}
\usepackage{graphicx}
\usepackage{microtype}
\usepackage{url}
\usepackage{array}
\usepackage{longtable}
\usepackage{enumitem}
\usepackage{xcolor}
\usepackage[
  colorlinks=true,
  linkcolor=black,
  citecolor=blue,
  urlcolor=blue
]{hyperref}
\hypersetup{
  pdftitle={Initial Inventory Decisions Without Demand History: An Empirical Study of Cross-Product Transfer},
  pdfauthor={Yihua Xu; Yan Lyu; Jiani He; Ishita Chirag Talati; You Lin; Shangjing Tang},
  pdfsubject={Cross-product transfer for cold-start inventory decisions},
  pdfkeywords={cold-start forecasting, intermittent demand, service parts, inventory optimization, decision-focused learning, analog transfer}
}
\title{Initial Inventory Decisions Without Demand History:\\ An Empirical Study of Cross-Product Transfer}

\author{Yihua Xu\thanks{Corresponding author: \href{mailto:yxu442@gmail.com}{yxu442@gmail.com}} \and
Yan Lyu \and Jiani He \and Ishita Chirag Talati \and You Lin \and Shangjing Tang\\[0.5em]
\normalsize Independent Researchers, United States\\
\small San Jose, CA; Boston, MA; Seattle, WA; Fremont, CA; New York, NY; Indianapolis, IN}
\date{}

\begin{document}
\maketitle
\begingroup
\renewcommand{\thefootnote}{}
\footnotetext{\scriptsize
\copyright~2026 IEEE. Personal use of this material is permitted.
Permission from IEEE must be obtained for all other uses, in any current or
future media, including reprinting/republishing this material for advertising
or promotional purposes, creating new collective works, for resale or
redistribution to servers or lists, or reuse of any copyrighted component
of this work in other works.}
\endgroup

\begin{abstract}
Organizations often must stock a new product before observing its demand. We study how product metadata and histories of other products can support this initial order. Under one cost- and constraint-aware decision rule, we compare global prediction from metadata, complete transfer of demand distributions from similar products, and learned transfer that can weight historical products differently for demand occurrence and positive demand size. The comparison links each representation to the resulting order, inventory cost, and service. Simple global or complete-transfer strategies provide attractive operating points across several settings. Separate occurrence and size weights improve the learned policy most clearly on Online Retail II; on BRAF they reduce cost relative to complete similarity while also reducing service, and an adapted zero-inflated Gamma baseline has a lower cost point estimate. A separate decision-tuning experiment shows how a higher shortage penalty changes the order and its cost--service outcome. The study therefore gives planners a practical way to compare cross-product evidence strategies before a launch.
\end{abstract}


\section{Introduction}

A planner must commit initial stock when a product is introduced, a replacement part begins supporting an asset, or a catalog addition first becomes orderable. Waiting for item-level history may delay procurement beyond the point when stock must be positioned. Yet ordering too little delays service, while ordering too much raises holding and obsolescence costs. The planner must therefore choose a quantity using product metadata, purchasing constraints, and demand observed for other products, but no demand from the target itself.

Existing global and analog methods provide ways to borrow information across products \cite{montero2021,nathan2026,easingwood1989,hasan2024,guo2025}, and contextual inventory methods connect predictions to order decisions \cite{ban2019,bertsimas2020,besbes2026contextual}. What remains difficult to judge is the operational consequence of how that borrowed evidence is organized. A representation that improves a forecast score need not change a constrained order; conversely, a small change in the estimated demand distribution can cross a minimum-order or capacity boundary. Comparing representations therefore requires a common decision setting in which lead time, costs, purchasing constraints, and evaluation demand are held fixed.

We study three strategies because they capture three meaningful choices available to a planner. Global prediction pools the historical catalog and maps product metadata directly to demand. Complete transfer retrieves similar products and combines their full empirical demand distributions. Learned transfer retains retrieval but estimates how much each historical product should contribute. All three feed the same constrained inventory decision, so their costs, service, and order quantities reveal the consequence of the evidence strategy rather than a different purchasing rule.

\begin{figure}[t]
\centering
\includegraphics[width=\textwidth]{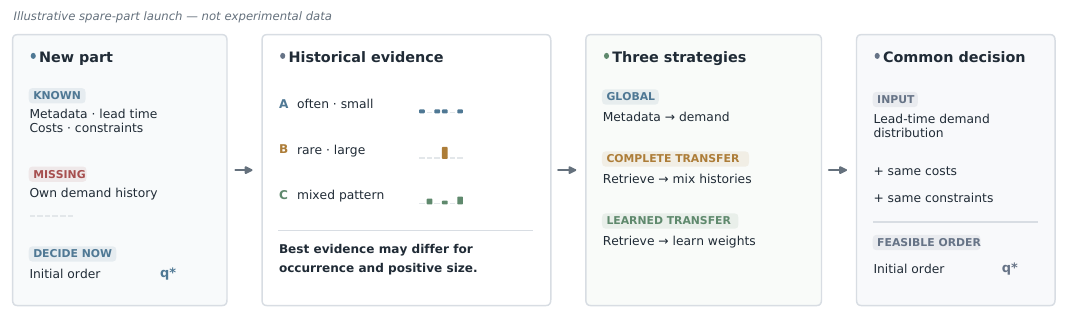}
\caption{Illustrative cold-start spare-part decision. At launch, the planner knows the product description, lead time, costs, and purchasing constraints, but the target demand strip is empty. Historical products can differ in demand frequency and positive demand size, so the best evidence for one component need not be best for the other. Global prediction, complete transfer, and learned transfer organize this evidence differently, then pass a lead-time demand distribution to the same constrained inventory decision. The demand strips are constructed for explanation and are not experimental observations.}
\label{fig:pipeline}
\end{figure}

Figure~\ref{fig:pipeline} grounds the comparison in a new spare-part decision. Intermittent demand has two distinct questions: whether any demand occurs and how large demand is when it is positive. A frequently requested low-volume part may inform the first question but not the second; a rarely requested assembly may do the reverse. Historical replay teaches a reusable rule for weighting these signals, which motivates comparing one shared weighting rule with separate occurrence and positive-size rules.

The study contributes three pieces of decision-relevant evidence. First, it converts global and retrieval-based demand representations into feasible orders under identical operating conditions. Second, it tests whether occurrence and positive demand size benefit from separate cross-product weighting rules. Third, it explains policy differences through the resulting order, holding and shortage costs, and fulfilled demand. The contribution is therefore a decision-level comparison and an empirical account of how cross-product evidence changes initial stock, rather than another forecast ranking.

\section{Related Work}

Intermittent-demand methods usually estimate arrival and size processes from the target's own series \cite{croston1972,syntetos2005,willemain2004}; probabilistic extensions estimate full lead-demand laws \cite{snyder2012}. Beyond inventory planning, probabilistic forecasting applications also combine quantile regression with conformal prediction to construct carbon-price prediction intervals \cite{wu2026eua}. Those methods become applicable after observations accumulate. We study the earlier decision, when the target has no demand history and evidence must come from other products.

Two broad approaches are closest. Global models pool a product panel and learn a direct mapping from metadata to demand \cite{montero2021}; a recent cold-start hurdle model, for example, predicts nonzero occurrence and positive magnitude before sampling a zero-inflated Gamma law \cite{nathan2026}. Analog methods instead retrieve related products and transfer their trajectories or intermittent patterns \cite{easingwood1989,hasan2024}. Bayesian lifecycle ensembles similarly form prelaunch distributions from comparable products and later update them with target sales \cite{guo2025}. We connect these families at the inventory decision: the same costs and constraints are applied to global predictions, mixtures of complete donor distributions, and learned donor-weight mappings.

Contextual newsvendor and predictive-to-prescriptive methods learn inventory actions from covariates and histories \cite{ban2019,bertsimas2020,besbes2026contextual}, while decision-focused learning and scenario generation tune predictions for downstream objectives \cite{mandi2022,hornewall2025scenario}. Retrieval-augmented forecasting retains local examples but typically uses one retrieval rule \cite{han2025raft}. Our learned transfer retains empirical distributions from identifiable historical products and allows occurrence and positive size to use different weights. The unresolved operational question---and the one evaluated here---is whether these different ways of borrowing history produce better initial orders once every policy faces the same costs and constraints.

\section{From Product Information to an Initial Order}
\label{sec:initial-order}

All three strategies follow the same operational sequence in Fig.~\ref{fig:pipeline}: identify usable historical evidence, construct the target's lead-time demand distribution, and convert that distribution into a feasible order. Global prediction learns the distribution directly from metadata across the historical catalog. Complete transfer retrieves similar products and mixes their full demand distributions. Learned transfer uses the same retrieval pool but learns how strongly each product should inform the target. This sequence separates the statistical question---how to represent demand---from the operational question---which order is worth placing.

At the decision date, every usable history ends before the target order is placed. A strategy produces a distribution $F$ for demand $D$ accumulated over the lead time. Given holding cost $h$, shortage cost $c$, fixed-order cost $k$, and feasible quantities $\mathcal Q$, the common decision is
\begin{equation}
 \begin{aligned}
 q^*=\arg\min_{q\in\mathcal Q}\;&
 \mathbb E_{D\sim F}[h(q-D)^+ + c(D-q)^+]\\
 &+k\mathbb 1[q>0],
 \end{aligned}
 \label{eq:decision}
\end{equation}
where $q$ is the initial order, $(x)^+=\max(x,0)$ is the positive part, and $\mathbb 1[\cdot]$ equals one when its condition holds and zero otherwise. A positive order incurs the fixed cost, and $\mathcal Q$ enforces capacity and any minimum positive order. The solver evaluates zero as well as feasible positive quantities. Realized demand after the cutoff scores the selected action but never enters that target's decision.

Because the public datasets do not identify launch dates, we emulate the information available at launch by hiding a mature product's demand history. The product becomes a retrospective decision case: information dated before a simulated ordering time is available to the policy, and subsequent demand is reserved for evaluation. We call that ordering time the \emph{cutoff}. Current stock and Min/Max planning fields are excluded. This historical replay makes many zero-history decisions observable under common conditions, although it does not reproduce every feature of a prospective launch.

\subsection{Step 1: retrieve historical products}

Retrieval asks which historical products are plausible sources of evidence for the target. We call each such historical product a \emph{donor}. For each target, transfer policies retrieve the ten donors with the most similar static metadata. MAN similarity uses product group, lead time, unit cost, inventory-cost rate, and minimum order quantity; BRAF uses description similarity together with price and lead time. Each donor contributes only demand observed before the cutoff. Global prediction does not retrieve donors: it learns a direct metadata-to-demand mapping from the historical panel.

\subsection{Step 2: construct lead-time demand}

The representation step turns historical evidence into demand over the procurement lead time. Complete transfer converts each retrieved history into an empirical lead-time distribution and mixes the distributions with uniform or metadata-similarity weights. Learned transfer uses the same histories but represents intermittent demand in two parts. Let $i$ index the target and $j$ a historical product. For product $j$, let $p_j$ be the probability that lead-time demand is positive, $G_j^+$ its demand-size distribution conditional on being positive, and $n_j^+$ its number of positive observations. The component-specific target distribution is
\begin{align}
 p_i^{\mathrm{raw}} &= \sum_j w^o_{ij}p_j,\\
 p_i &= \operatorname{logit}^{-1}\!\left(\operatorname{logit}(p_i^{\mathrm{raw}})+b\right), \label{eq:occ-calibration}\\
 G_i^+ &= \sum_{j:n_j^+>0}\bar w^m_{ij}G_j^+,\\
 F_i &= (1-p_i)\delta_0+p_iG_i^+,
 \label{eq:hurdle}
\end{align}
where $w^o_{ij}$ weights donor $j$ when estimating occurrence, and $\bar w^m_{ij}$ weights it when estimating positive demand size after donors without positive observations are removed and the remaining weights are renormalized. The functions $\operatorname{logit}(p)=\log[p/(1-p)]$ and $\operatorname{logit}^{-1}$ convert between probabilities and log-odds, and $\delta_0$ places probability at zero demand. The offset $b$ performs \emph{occurrence probability calibration}: it is selected on validation products to align predicted and observed occurrence, without changing positive-size weights. The shared-weight policy learns one weighting rule for both components; component-specific transfer learns two.

The weighting rule is a small scoring model rather than a lookup table of preferred donors. For each retrieved donor it observes four quantities available at the cutoff: metadata similarity to the target, the donor's lead-time demand frequency, the amount of positive-demand history supporting that estimate, and its mean positive lead-time demand. Standardized versions of these quantities receive learned coefficients; a softmax converts the scores into nonnegative weights that sum to one, with weak or conflicting evidence moving weights toward uniform. The output is therefore a reusable mapping from target--donor evidence to occurrence and positive-size weights. Full coefficients and shrinkage parameterization are reported in the technical supplement.

The lead-time samples assume that visible periods are exchangeable within a product: one-period demands are independently resampled and summed over the lead horizon. This preserves intermittency but not autocorrelation or seasonality.

\subsection{Learning without target demand}

Historical replay supplies training cases without using the new target's future. One fitting product at a time is treated as new and removed from its donor pool. Its pre-cutoff information produces donor weights, a demand distribution, and an order; its post-cutoff demand then scores that candidate rule. Separate validation products select the rule and the occurrence-calibration offset, while evaluation products are used only for final reporting. Five fitted rules are ensembled. Thus learning produces coefficients that can be applied to a genuinely unseen target; it does not inspect that target's future and then choose favorable donors. Exact loss weights, candidate budgets, time windows, and seeds remain in the reproduction materials.

\subsection{Step 3: choose the order}

Every strategy feeds its demand representation to Eq.~\eqref{eq:decision}. The solver evaluates feasible distribution breakpoints, respects capacity and the minimum positive order, adds fixed-order cost when an order is placed, and compares the best positive order with zero. The shortage-to-holding ratio changes this decision but not the donor weights. Thus policy comparisons reflect different uses of historical information under a common operational objective.

\section{Experimental Design}

The evaluation follows the causal chain of the decision: historical evidence changes a demand representation, the representation changes a feasible order, and the order determines cost and service. We therefore ask three questions. How useful are simple global and complete-transfer strategies under realistic purchasing conditions? When does learning separate relations for occurrence and positive size add value? How do the resulting orders explain changes in holding cost, shortage cost, and fulfilled demand?

\subsection{Data and matched operating grid}

MAN and BRAF are service-parts datasets from de Haan's forecasting benchmark repository \cite{dehaan2021}. Both contain intermittent demand and static product information. MAN provides weekly histories together with product groups, lead times, costs, minimum order quantities, and fixed-order information; BRAF provides monthly histories, descriptions, prices, and lead times. Each evaluation uses 250 target products. Together they test whether the same evidence strategies remain useful when the available metadata and purchasing constraints differ.

Online Retail II from the UCI Machine Learning Repository \cite{uci502} broadens the study to weekly retail sales with product descriptions and 120 evaluation products. The Corporaci\'on Favorita grocery dataset \cite{favorita2017} adds daily sales, categorical item metadata (family, class, and perishability), and 250 evaluation products. Retail transactions are treated as sales rather than unconstrained demand; returns that produce negative item-period totals are clipped to zero. In both retail settings, evaluation products are isolated from fitting, preprocessing, donor construction, model selection, and probability calibration. Table~\ref{tab:protocol} emphasizes what each environment contributes to the comparison; exact cutoffs, horizons, task counts, and preprocessing specifications are in the public supplement.

\begin{table}[t]
\caption{Operational environments. A cutoff is the simulated ordering time: only earlier information is available to a policy, and later demand evaluates its order. Exact cutoffs, horizons, and task counts are reported in the public supplement.}
\label{tab:protocol}
\centering
\footnotesize
\setlength{\tabcolsep}{3.5pt}
\begin{tabular}{p{0.11\textwidth}p{0.18\textwidth}p{0.28\textwidth}p{0.33\textwidth}}
\toprule
Data & Operational setting & Available information & What it lets us examine \\
\midrule
BRAF & Monthly service parts & Descriptions, price, lead time & Transfer with sparse demand when order constraints are comparatively simple. \\
MAN & Weekly service parts & Product groups, costs, lead time, minimum order, fixed-order cost & Whether evidence strategies remain useful when procurement rules create discrete order choices. \\
Online Retail II & Weekly retail sales & Product descriptions & Same-domain learning followed by decisions for isolated evaluation products. \\
Favorita & Daily grocery sales & Family, class, perishability & Transfer to a larger-volume retail environment with categorical metadata. \\
\bottomrule
\end{tabular}
\end{table}

\subsection{Comparators}

The first comparison asks whether learning a detailed donor relation is necessary for a useful decision. Single transfer uses one retrieved product. Complete uniform and complete similarity combine several full donor distributions, using equal and metadata-similarity weights, respectively. Global quantile learns demand quantiles directly from metadata. Together, these policies cover a progression from direct global prediction to increasingly structured retrieval without presuming that the most elaborate representation will produce the best order.

The second comparison tests whether occurrence and positive demand size benefit from different weighting rules. The matched shared-weight policy uses one learned rule for both components, whereas component-specific transfer learns one for each. This full-policy comparison measures the practical value of the complete component-specific design. A narrower coefficient-sharing control holds features and fitting fixed and changes only whether coefficients are shared; it helps distinguish the sharing choice from other configuration differences, subject to the finite search budget.

An adapted zero-inflated Gamma Monte Carlo baseline (ZIG--MC) provides a second non-retrieval comparison. It uses the gradient-boosted tree model CatBoost to predict zero-demand probability and positive demand size, then samples demand scenarios following \cite{nathan2026}. Like every other strategy, its scenarios enter the same purchasing constraints and cost objective.

\subsection{Matched historical replay}

Every policy is evaluated at the same target, cutoff, lead horizon, future demand, costs, and purchasing constraints. The cutoff-visible donor histories form empirical demand scenarios as described in Section~\ref{sec:initial-order}. This matched replay makes a cost or service difference attributable to the policy's use of historical evidence rather than a different operating case. Detailed retrieval specifications, ZIG--MC settings, and metadata perturbations are provided with the reproduction materials.

\subsection{Outcomes and uncertainty}

Mean realized replenishment cost is the primary outcome because it evaluates the action the planner takes. For each evaluation task, \emph{service} is $1$ when realized demand $y=0$ and $\min(q,y)/y$ otherwise; reported service is the mean of these task-level fulfilled-demand proportions, not a pooled fill rate. Mean order size and the holding and shortage components explain how a policy reaches its cost--service outcome. Pairwise 95\% percentile intervals resample target products while retaining each product's repeated cutoffs and operating conditions. Search stability, probability scores, tail cost, donor-history removal, and metadata perturbations are secondary diagnostics reported with the reproduction materials.

\subsection{Target separation and service calibration}

The service-tuning experiment asks whether a lower-cost policy simply orders less and serves less demand, and what it costs to move toward a higher-service decision. Unlike occurrence probability calibration in Eq.~\eqref{eq:occ-calibration}, this experiment leaves the fitted demand distribution unchanged. On BRAF, 60 historical products fit the component-specific rule and a disjoint set of 20 selects the lowest-cost multiplier on the shortage penalty that reaches complete similarity's validation service. A larger multiplier generally favors a larger order. The multiplier is then fixed for 250 evaluation products, and every order is scored using the original operating costs rather than the inflated tuning penalty. This smaller experiment supports paired conclusions only within its own protocol, not numerical comparisons with the main BRAF table.

\section{Results}

\begin{figure}[!t]
\centering
\includegraphics[width=\textwidth]{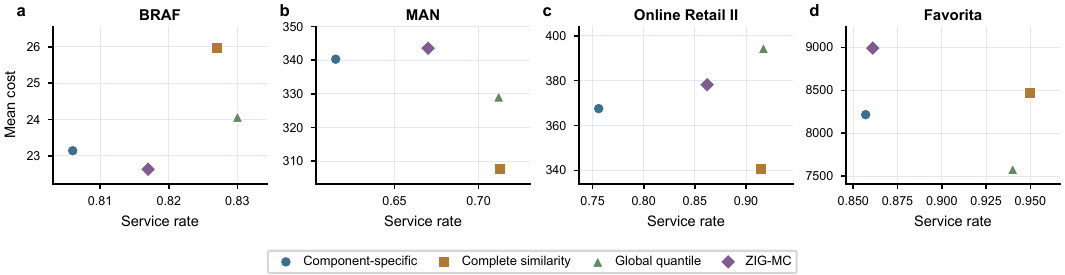}
\caption{Cost and service for four representative strategies: component-specific transfer, complete similarity, global quantile, and an adapted zero-inflated Gamma Monte Carlo baseline (ZIG--MC). Complete similarity is complete transfer with metadata-similarity weights. Lower cost and higher service are preferred. Cost scales differ by dataset, and the discrete policy points do not define a continuous frontier.}
\label{fig:cost-service}
\end{figure}

\subsection{Simple cross-product strategies are competitive}

The first finding is that a planner can obtain competitive initial orders without learning a detailed donor-weight mapping. Figure~\ref{fig:cost-service} is the primary view because it shows cost and service together. Complete similarity occupies an attractive operating point on MAN and Online Retail II: it has the lowest mean-cost point estimate and high service in both settings. Global quantile has the lowest mean-cost point estimate on Favorita while retaining .940 service. These outcomes establish global prediction and complete transfer as substantive operating choices; learning donor weights is an additional option, not a prerequisite for cross-product decisions. Table~\ref{tab:main} gives the corresponding core values and paired component-specific contrast.

\begin{table}[t]
\caption{Core policy comparisons. Cost is lower-is-better; service is fulfilled demand. CS denotes component-specific transfer. The final column is the CS minus complete-similarity cost with a target-resampled 95\% interval, retaining repeated conditions within target. Full baseline and auxiliary results are in the public supplement.}
\label{tab:main}
\centering
\footnotesize
\setlength{\tabcolsep}{4.0pt}
\begin{tabular}{llrrl}
\toprule
Data & Policy & Cost & Service & CS $-$ complete similarity [95\% interval] \\
\midrule
BRAF & Component-specific transfer & 23.14 & .806 & $-2.82$ [$-5.32,-0.24$] \\
& Complete similarity & 25.96 & .827 & --- \\
& Global quantile & 24.07 & .830 & --- \\
& ZIG--MC & 22.63 & .817 & --- \\
\midrule
MAN & Component-specific transfer & 340.31 & .615 & $32.74$ [$22.47,44.31$] \\
& Complete similarity & 307.57 & .713 & --- \\
& Global quantile & 329.15 & .712 & --- \\
& ZIG--MC & 343.58 & .670 & --- \\
\midrule
Online Retail II & Component-specific transfer & 367.53 & .756 & $27.02$ [$-57.47,126.54$] \\
& Complete similarity & 340.51 & .915 & --- \\
& Global quantile & 394.44 & .917 & --- \\
& ZIG--MC & 378.12 & .862 & --- \\
\midrule
Favorita & Component-specific transfer & 8217 & .857 & $-247$ [$-1474,1077$] \\
& Complete similarity & 8465 & .950 & --- \\
& Global quantile & 7582 & .940 & --- \\
& ZIG--MC & 8990 & .861 & --- \\
\bottomrule
\end{tabular}
\end{table}

BRAF illustrates why the joint view matters. Component-specific transfer costs 23.14 versus 25.96 for complete similarity, a paired difference of $-2.82$ with interval $[-5.32,-0.24]$, but service is .806 rather than .827. The adapted ZIG--MC baseline has a still lower cost point estimate of 22.63. The evidence therefore identifies several usable operating points rather than one policy that dominates on both outcomes. The complete baseline table and all pairwise intervals remain available in the supplement.

\subsection{Separate mappings add value in selected settings}

The second finding is that separate occurrence and positive-size rules can improve the learned policy, although the effect is not uniform. On Online Retail II, component-specific transfer costs 367.53 with service .756, versus cost 422.91 and service .649 for the matched shared-weight policy. The paired cost difference is $-55.38$, or 13.1\%, with interval $[-83.00,-27.59]$. This is a learned-family design comparison: it shows the value of component separation relative to a shared learned rule, not superiority over global or complete transfer. The BRAF improvement is smaller ($-1.43$, interval $[-2.79,-0.01]$), while the MAN and Favorita intervals span zero.

The strict coefficient-sharing control asks a narrower question than the full-policy comparison: with the same features and fitting setup, what changes when coefficients are separate rather than shared? Separate coefficients improve the fitted solution on Online Retail II and MAN, while BRAF and Favorita are less distinct. Search-budget and seed variation changes the size of these gains, so the evidence supports useful flexibility in the evaluated fits rather than a general success condition. Absolute costs, service, paired differences, intervals, and search results for this control are available in the public technical supplement.

\subsection{Order size explains cost--service consequences}

The third finding explains how representation becomes an operating consequence: it changes the order. On BRAF, component-specific transfer orders 6.41 units on average versus 11.52 for complete similarity. The smaller order saves enough holding cost to offset its larger shortage cost, while service moves from .827 to .806. On MAN, the smaller component-specific order has the opposite cost consequence because shortage cost dominates the holding saving. An estimated demand distribution is therefore valuable only through the order it induces under the local cost and purchasing conditions.

The decision-tuning experiment makes this mechanism explicit. Holding the fitted component-specific distributions fixed, validation-selected shortage multipliers increase the mean order from 7.26 to 12.17 and service from .808 to .829. All outcomes are then evaluated under the original costs: mean cost rises from 22.07 to 25.86, a paired increase of 3.80 with interval $[1.25,7.87]$. Complete similarity costs 24.05 at service .825 in the same experiment. The tuned learned policy therefore reaches slightly higher observed service at 1.81 greater cost, with interval $[0.06,4.98]$. This quantifies the inventory consequence of changing the decision penalty without refitting the demand distribution.

Input-quality and cost-ratio analyses reinforce the same mechanism. Metadata corruption has larger cost effects on MAN than BRAF, and policy differences grow as shortages become more expensive. Complete tables for coefficient sharing, search sensitivity, input perturbations, and cost decomposition are supplied with the reproduction materials.

\begin{figure}[t]
\centering
\includegraphics[width=0.88\textwidth]{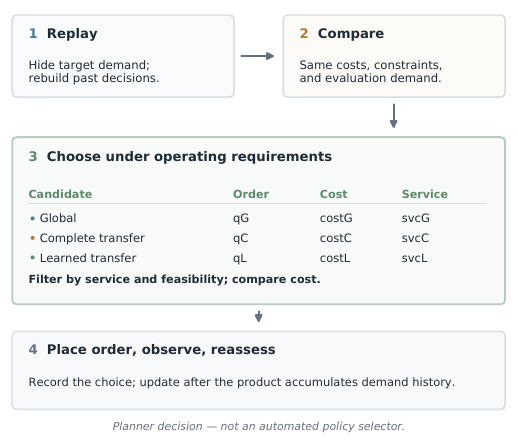}
\caption{Using retrospective evidence to choose an initial-stock policy. Historical replay produces an order, cost, and service summary for each candidate under common operating conditions. The planner states service and purchasing requirements, compares cost among feasible candidates, places the initial order, and reassesses after target history arrives. This is a human decision workflow, not an automated policy-selection algorithm.}
\label{fig:policy-selection}
\end{figure}

\section{Implications for Practice}

Figure~\ref{fig:policy-selection} shows how to use the evidence for a new application. Historical replay supplies each candidate policy's order, cost, and service under the costs, lead time, and purchasing constraints expected for the new item. The organization first states its acceptable service requirement and nonnegotiable procurement conditions. It then compares cost and operational feasibility among candidates that meet those requirements, rather than choosing from a cross-dataset ranking or a forecasting score.

For example, consider the illustrative spare part in Fig.~\ref{fig:pipeline}. Its supplier imposes a minimum order, and a stockout may delay equipment repair. Replay may show that complete transfer reaches the required service level with a larger initial order, whereas learned transfer carries less stock but falls below that requirement. The planner would first discard the infeasible service option, then compare the remaining policies on cost and order exposure. If no candidate meets both requirements, decision tuning can test whether a larger shortage penalty produces an acceptable order; the resulting order is still evaluated using the original operating costs. This example illustrates the decision process rather than a measured outcome for a particular new part.

The selected candidate produces the initial order. The planner records the chosen policy, order, service requirement, and constraints, then re-evaluates the choice when the product accumulates its own demand history. The study therefore supplies evidence for a repeatable planning discussion without claiming to automate the organization's service or cost priorities.

\section{Limitations and Reproducibility}
\label{sec:limitations}

The study retrospectively hides mature-product histories rather than observing prospective launches, and retail transactions record sales rather than unconstrained demand. Online Retail II and Favorita products are isolated from fitting and calibration, whereas the service-parts populations were available during study development. The BRAF decision-tuning analysis is therefore exploratory even though its evaluation outcomes are excluded from fitting and multiplier selection. It also uses a smaller fitting set and search budget than the main comparison, so only contrasts within that experiment are interpretable.

The empirical lead-time demand construction independently resamples visible periods and may miss autocorrelation or seasonality. Search sensitivity also limits claims about separate occurrence and positive-demand-size coefficients, and the current ablations do not isolate every combination of similarity weighting, shrinkage, calibration, and training loss. These are priorities for prospective evaluation; full auxiliary results and reproducibility details accompany the code.

Code, configurations, outputs, and supporting technical materials are available in the public repository; Appendix~\ref{app:reproduction} identifies the frozen release and principal result families.

\section{Code and Data Availability}

The public reproduction repository contains the implementation, experiment configurations, result outputs, and reproduction documentation used for this study. The archived research materials are frozen at release tag \texttt{v1.1.0-\allowbreak camera-\allowbreak ready}:
\begin{center}
\url{https://github.com/yvonnexu442/cold-start-inventory-transfer}
\end{center}
The repository does not redistribute third-party datasets. BRAF and MAN are obtained through the forecasting benchmark repository cited in the manuscript; Online Retail II is obtained from the UCI Machine Learning Repository; and the Corporaci\'on Favorita data are obtained from the cited Kaggle competition page. Users remain responsible for each data provider's access terms.

\section{Conclusion}

Initial inventory without target history is a decision about how evidence from other products should change an order under real operating constraints. This study evaluates global prediction, complete transfer, and learned transfer through the orders, costs, and service they produce under common conditions. The results show that simple cross-product strategies are strong candidates, while separate occurrence and positive-size weighting adds useful flexibility in some learned-policy comparisons. More broadly, the framework makes the consequences of a demand representation visible at the point that matters to a planner: the feasible initial order and its cost--service outcome.

\section*{Acknowledgment}

The authors used OpenAI ChatGPT and OpenAI Codex for language and LaTeX editing, figure and experiment scripting, experiment execution, and numerical verification. The authors reviewed all generated or modified material and take responsibility for the final manuscript.

\clearpage
\appendix
\section{Datasets and Experimental Protocols}
\label{app:protocols}

The four evaluations use the information boundary described in the main text: within each specified experiment, an evaluation product contributes no target-demand observation to retrieval, preprocessing, fitting, probability calibration, or model selection. This is procedural exclusion, not a claim that all populations were unseen during study development: the service-parts populations were previously available, while Online Retail II and Favorita evaluation products were isolated from their experimental pipelines. Historical products are hidden in turn to form leave-one-product-out pseudo-target tasks. The public configurations record dataset-specific cutoffs, lead-time horizons, product populations, operating grids, and random seeds. BRAF and MAN are intermittent service-parts panels; Online Retail II and Favorita are retail sales panels. Negative retail item-period totals are clipped to zero. Because retail sales can be censored by availability, they are not interpreted as unconstrained demand.

The main evaluations contain 250 BRAF products, 250 MAN products, 120 Online Retail II products, and 250 Favorita products. The fixed-policy BRAF service-calibration experiment uses 60 historical pseudo-target products per cutoff for fitting, the next 20 products in a frozen outcome-independent permutation for multiplier selection, and 250 further products for evaluation. Its smaller fitting population and search budget make only within-protocol contrasts interpretable.

For every method, evaluation fixes the target, cutoff, future lead-demand realization, lead horizon, costs, and purchasing constraints. Service is the mean task-level served-demand proportion: it equals one when realized demand is zero and $\min(q,y)/y$ otherwise. It is not a pooled fill rate. Pairwise intervals resample target products while retaining repeated operating conditions within each target.

\section{Demand Representation and Donor Retrieval}
\label{app:demand}

Global prediction fits a mapping from the historical product panel and target metadata to demand quantiles or a two-part parametric demand law; it does not retrieve ten donors for each target. Complete transfer retrieves ten eligible historical products and retains every donor's complete empirical lead-demand distribution. Uniform and metadata-similarity weights form the mixture laws. Learned transfer uses the same type of donor pool but learns donor contribution. Its shared policy uses one learned mapping for occurrence and positive size. Its component-specific policy learns separate mappings, after which donors without positive samples are removed from the positive-size mixture and the remaining weights are renormalized.

Let $p_i^{\mathrm{raw}}$ denote the occurrence probability assembled from donor occurrence rates. The reported learned policy uses the validation-fitted logit intercept $b$ in Eq.~\eqref{eq:occ-calibration} before constructing the hurdle law in Eq.~\eqref{eq:hurdle}. Equation~\eqref{eq:occ-calibration}, rather than the final mixture equation, is the occurrence-probability calibration step.

With the similarity-residual parameterization, learned residual scores are added to clipped, renormalized similarity log weights. A zero residual therefore recovers the pre-shrinkage similarity anchor. Evidence-dependent shrinkage can subsequently move final weights toward uniform. Lead-time demand is constructed by independently resampling cutoff-visible periods and summing over the lead horizon. This preserves intermittency but does not preserve autocorrelation or seasonality.

\section{Model Fitting and Calibration}
\label{app:fitting}

Within each specified experiment, evaluation products are excluded from retrieval, fitting, preprocessing, calibration, and model selection. This separation coexists with prior development exposure to the service-parts populations (Section~\ref{sec:limitations}); Online Retail II and Favorita use independently isolated evaluation products. The BRAF service-calibration experiment is retrospective and exploratory despite outcome-blind model and multiplier selection. Five fitted policies are ensembled. The learned objective combines normalized inventory cost with occurrence and positive-size probability terms. Candidate budgets, seeds, loss weights, feature standardization, hyperparameter grids, and dataset-specific settings are frozen in \texttt{configs/ai\_darld\_v3.yaml} and the corresponding result-family configurations in the repository.

The common optimizer minimizes holding, shortage, and fixed-order cost over the feasible set, including zero and, where supplied, minimum-order and capacity constraints. A service-calibration multiplier changes only the shortage penalty used to choose an order. Evaluation always scores that order under the original operating costs.

\section{Additional Experimental Results}
\label{app:additional}

The fixed-policy BRAF experiment selects from shortage multipliers $1$, $1.25$, $1.5$, $2$, $3$, $4$, $6$, and $8$. Selection is performed separately by cutoff and shortage-to-holding ratio while pooling two lead-time and three capacity regimes. The selected multiplier is the lowest-original-cost feasible multiplier whose calibration service reaches complete similarity's calibration service; all nine cells are feasible. Evaluation intervals use 4,000 deterministic target-clustered bootstrap draws with seed 20261112.

\begin{table}[ht]
\centering
\caption{Fixed-policy BRAF service-calibration results. Costs are evaluated under the original operating objective.}
\label{tab:service-calibration}
\small
\begin{tabular}{lrrrrrr}
\toprule
Policy & Cost & Service & Order & Holding & Shortage & Fixed \\
\midrule
Component-specific, multiplier 1 & 22.07 & .808 & 7.26 & 5.37 & 16.69 & 0.00 \\
Validation-selected multiplier & 25.86 & .829 & 12.17 & 10.99 & 14.87 & 0.00 \\
Complete similarity, multiplier 1 & 24.05 & .825 & 11.41 & 8.93 & 15.12 & 0.00 \\
\bottomrule
\end{tabular}
\end{table}

Calibration increases the learned policy's mean order by 4.91 units (95\% target-clustered interval $[4.20,5.69]$) and service by .0216 ($[.0186,.0247]$). Under original costs, mean cost rises by 3.80 ($[1.25,7.87]$). Against complete similarity within this protocol, calibrated learned transfer has service higher by .0041 ($[.0019,.0064]$) and cost higher by 1.81 ($[.06,4.98]$). This retrospective experiment is exploratory because the BRAF evaluation population had been examined during study development.

Targeted component checks show that conclusions depend on dataset and fit. Removing the similarity anchor produces no clear cost change on BRAF or MAN. Refitting without shrinkage slightly lowers BRAF cost but raises MAN cost. Setting the fitted occurrence-calibration intercept to zero produces little BRAF cost change, whereas calibration is associated with lower MAN cost and higher service. These comparisons mix fixed-parameter and refitted ablations and do not identify independent causal contributions or interactions.

The strict shared-versus-separate control holds features, similarity anchoring, shrinkage, occurrence calibration, loss, donor pools, seeds, and solver fixed. Directions change across search budgets on MAN and BRAF and vary across seeds. Thus the evidence supports a selective, search-sensitive benefit rather than a stable advantage.

\section{Robustness and Decision-Tuning Analyses}
\label{app:robustness}

The main learned-transfer sampler assumes exchangeability of visible periods. An earlier diagnostic compared IID occurrence/size sampling with contiguous donor blocks for a different complete-transfer family; it does not evaluate the final component-specific hurdle law and is not evidence of temporal robustness. A valid component-specific dependence analysis would need to specify how separate occurrence and positive-size relations map to an ordered block without replacing the learned law with a single donor-weight vector. That analysis has not been run. Autocorrelation and seasonality remain limitations.

Metadata perturbation, donor-history removal, shortage-to-holding ratio analyses, probability scores, tail-cost diagnostics, and cost decompositions are retained in the frozen outputs. The repository result identities should not be interchanged merely because rounded costs are similar.

\section{Reproduction Details}
\label{app:reproduction}

The \href{https://github.com/yvonnexu442/cold-start-inventory-transfer/tree/v1.1.0-camera-ready}{frozen public release} identifies the authoritative result families: \path{historical_support_v4_authority} for the main service-parts results, \path{uci_confirmation_v3} for Online Retail II, \path{favorita_confirmation_v1} for Favorita, \path{strict_shared_separate_corrected_v2} for coefficient sharing, and \path{service_calibration_fixed_policy_braf_v2} for fixed-policy calibration. The release includes configuration files, scripts, output summaries, and manifests. Third-party raw datasets must be obtained from their cited providers.

\section{Supplementary Limitations}

Historical replay is not prospective launch validation. Product histories are treated as exchangeable within the resampling construction, and retail transactions are observed sales. Search sensitivity limits general claims about coefficient separation. No unified auxiliary-loss-only refit or complete factorial component ablation is available. These limits qualify generalization beyond the reported decision tasks and operating grids.

\bibliographystyle{unsrt}
\bibliography{references}

\end{document}